\documentclass[journal]{IEEEtran}

\usepackage{fontspec}
\usepackage{amsmath,amssymb,amsfonts}   \usepackage{bm}                         \usepackage{dsfont}                     \usepackage{array}                      \usepackage{graphicx}                   \usepackage{booktabs}                   \usepackage{multirow}                   \usepackage{cite}                       \usepackage{capt-of}
\usepackage{balance} \usepackage{xcolor} \usepackage[hidelinks]{hyperref} \usepackage{orcidlink} \usepackage{eso-pic}   
\newcommand{\R}{\mathbb{R}}

\newif\ifarxivprint
\arxivprinttrue

\graphicspath{{figures/}}

\begin{document}

\bstctlcite{BSTcontrol}

\title{BriLL: Bridging the Perception Gap in LiDAR Height Maps for Humanoid Locomotion}

\ifarxivprint
\author{Yiwen~Wang,$^{1,\dagger}$\,\orcidlink{0009-0004-6099-7129} Sicen~Li,$^{1,2,\dagger}$\,\orcidlink{0000-0002-2049-8921},
Xi-kun~Liu,$^{2}$\,\orcidlink{0000-0003-2618-1172} Ruiqi~Yu,$^{1}$\,\orcidlink{0009-0002-3566-968X} Linqiang~Zheng,$^{2}$\,\orcidlink{0009-0001-1957-0631} Chao~Li,$^{2}$\,\orcidlink{0009-0005-7199-1985},
Jun~Wu,$^{1,3}$\,\orcidlink{0000-0002-1388-7451} and
Qiuguo~Zhu$^{1,*}$\,\orcidlink{0000-0002-4965-5126}\thanks{$^{1}$College of Control Science and Engineering, Zhejiang University,
Hangzhou 310027, China.}\thanks{$^{2}$Yunshenchu Technology Co., Ltd., Hangzhou, China.}\thanks{$^{3}$Zhejiang Key Laboratory of Additive Manufacturing Technology
and Equipment, Hangzhou, China.}\thanks{$^{\dagger}$Yiwen~Wang and Sicen~Li contributed equally to this work.}\thanks{$^{*}$Corresponding author: Qiuguo~Zhu (\texttt{qgzhu@zju.edu.cn}).}\thanks{Email: \texttt{\{yiwen\_wang, 0625416, yrq, \mbox{junwuapc}, qgzhu\}@zju.edu.cn},
\texttt{xi-kun.liu@connect.polyu.hk}, \texttt{\mbox{zhenglinqiang}@deeprobotics.cn}, \texttt{lichao@deeprobotics.cn}.}\thanks{Supplementary video: \href{https://youtu.be/Fq-KC2Ob_04}{\texttt{https://youtu.be/Fq-KC2Ob\_04}}}}

\markboth{IEEE Robotics and Automation Letters. Draft version.}{Wang et al.: BriLL: Bridging the Perception Gap in LiDAR Height Maps for Humanoid Locomotion}
\else
\author{Anonymous Author(s)}

\markboth{IEEE Robotics and Automation Letters. Draft version.}{BriLL: Bridging the Perception Gap in LiDAR Height Maps for Humanoid Locomotion}
\fi

\maketitle

\ifarxivprint
\AddToShipoutPictureBG*{\put(\LenToUnit{0.5\paperwidth},\LenToUnit{0.3in}){\makebox(0,0)[b]{\parbox[b]{0.92\paperwidth}{\centering\scriptsize
    This paper has been submitted to the IEEE Robotics and Automation
    Letters (RA-L) for possible publication.\\
    Copyright may be transferred without notice, after which this version
    may no longer be accessible.\par}}}}
\fi

\begin{abstract}
Humanoid robots require reliable terrain perception when traversing complex terrains such as stairs, high platforms, and gaps. Light detection and ranging (LiDAR) height maps can provide structured terrain information, but point cloud noise, occlusion, and odometry drift cause real-world height maps to deviate from simulation inputs, degrading foot-placement accuracy and locomotion stability. To this end, we propose BriLL, a perceptive locomotion framework for humanoids that combines a Height-Reference-Invariant Terrain Representation with onboard mapping. We subtract the map mean to remove uniform vertical offsets. An encoder fuses the resulting height map with proprioceptive observation history to produce a terrain representation for the policy. During training, a decoder reconstructs the noise-free height map from this representation. The onboard mapping pipeline fuses point clouds from multiple frames, combining tread-structure-guided completion with high-frequency pose alignment to improve the geometric quality of the height map. In simulation, the average success rate across the five terrain classes approaches that of the ideal-map reference. We deploy a single policy zero-shot on a full-size humanoid robot, achieving stable traversal of diverse terrains as well as reliable locomotion under challenging conditions such as water puddles and low light at night.
\end{abstract}


\section{Introduction}
\label{sec:intro}

Reliably traversing stairs, high platforms, and gaps is a fundamental capability for humanoid robots entering real-world environments. Faced with abrupt height changes and limited support regions, the robot needs to adjust its gait and foot placement precisely. Reinforcement-learning-based perceptive locomotion methods have made significant progress in this field \cite{luo2024pie,yu2025ssr}. Among these methods, end-to-end policies based on depth images are limited by the camera field of view and are also susceptible to lighting conditions \cite{zhu2026hiking,li2025kivi}. Other methods construct robot-centric local height maps based on light detection and ranging (LiDAR)-inertial odometry (LIO) \cite{fu2026glad,he2025ame}; these methods generalize better under sensor field-of-view limitations and environmental disturbances.

\begin{figure}[!t]
\centering
\includegraphics[width=\columnwidth]{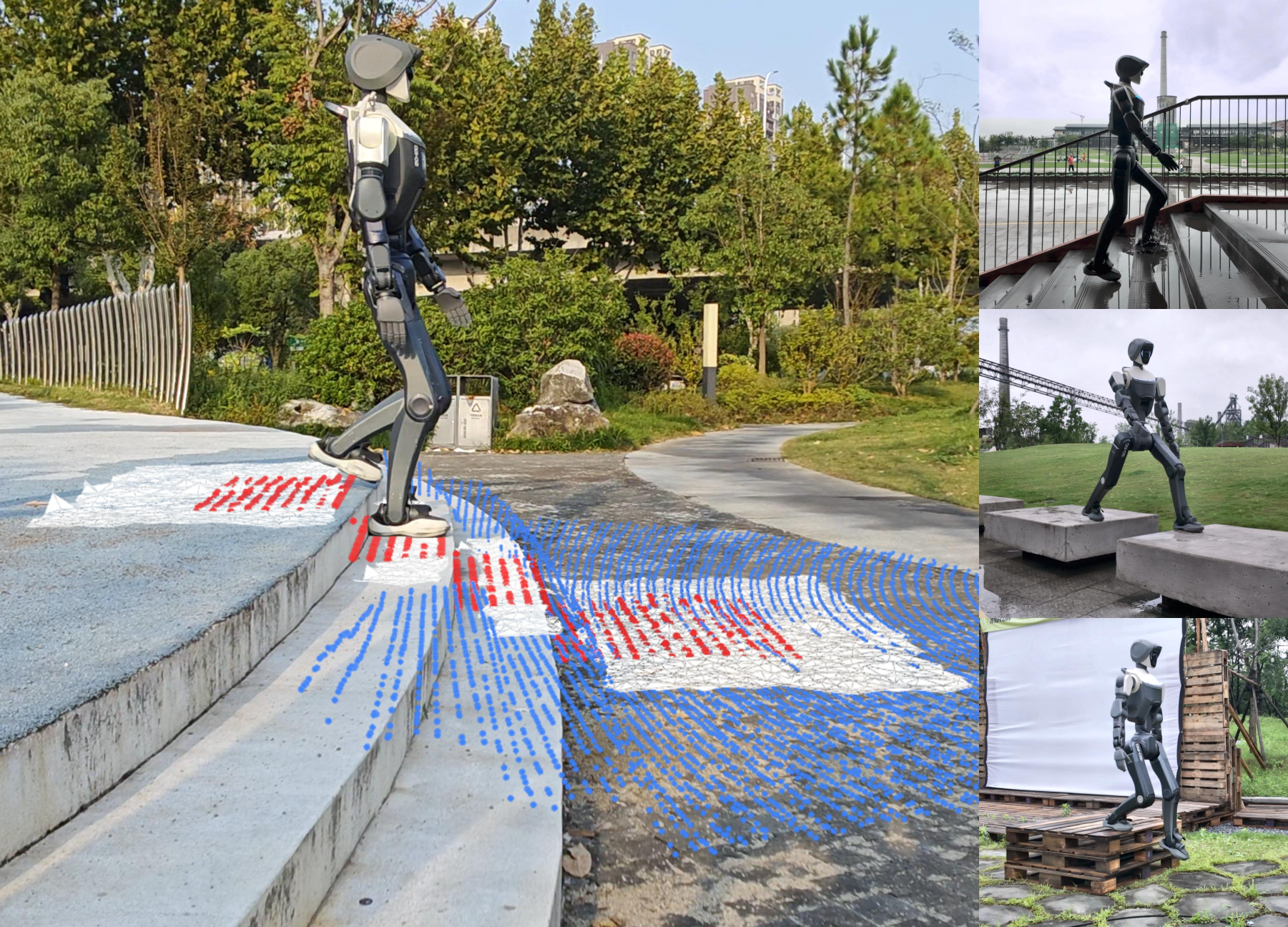}
\caption{Based on onboard LiDAR height maps, BriLL enables a humanoid robot to achieve stable traversal of discrete terrains such as stairs, gaps, and high platforms. Blue points represent the LiDAR point cloud, the white mesh visualizes the support point set, and red points denote the onboard height map.}
\label{fig:teaser}
\end{figure}

However, in real-world deployment, mapping errors can affect the estimation of the robot's height relative to the terrain and the geometric representation of the local terrain. Contact-induced disturbances can cause localization drift \cite{wang2026apex}, which misaligns the height map with the actual terrain, and the resulting vertical offset biases the estimated terrain heights relative to the robot. For holes in local height samples caused by occlusion and sparse sampling, naive smooth interpolation tends to blur critical support-surface boundaries \cite{jiang2026omni}. In addition, point cloud noise, residual ghost artifacts, and map update lag further enlarge the discrepancy between real-world height maps and simulation inputs. Although perception-oriented domain randomization helps improve deployment robustness \cite{plozza2025elmap}, maintaining terrain adaptation under height-map degradation remains a difficult problem for policy transfer.

To bridge this perception gap, we introduce BriLL, a LiDAR-based perceptive locomotion framework that integrates terrain representation learning with onboard mapping (Fig.~\ref{fig:teaser}). On the training side, we construct a Height-Reference-Invariant Terrain Representation by subtracting the map mean to remove uniform vertical offsets, fusing the resulting height map with proprioceptive observation history, and supervising reconstruction with a noise-free height map. On the mapping side, BriLL extends coverage by fusing point clouds from multiple frames and fills missing height samples using priors on tread structure, improving the completeness and fidelity of the local terrain representation. The onboard pipeline processes point clouds at a low frequency and resamples the local height map at a high frequency using the latest robot pose to reduce motion-induced map misalignment. We deploy the learned policy zero-shot on a DR02 full-size humanoid robot, validating its stable traversal capability over diverse real-world terrains. Experimental and ablation results show that BriLL helps bridge the perception gap between simulated and real-world height maps.

Our main contributions are summarized as follows:
\begin{itemize}
\item We propose a Height-Reference-Invariant Terrain Representation and combine the proprioceptive observation history with reconstruction supervision to compensate for the loss of information about the robot's height relative to the terrain, supporting perceptive locomotion under degraded observations.
\item We propose an onboard height-map generation pipeline for humanoid terrain traversal, which combines temporal point cloud maintenance, tread-structure-guided completion, and dual-rate updates to improve the quality of local terrain representation.
\item We validate BriLL's effectiveness in bridging the perception gap through extensive simulation and real-world experiments. We deploy a single policy zero-shot on a full-size humanoid robot, achieving stable locomotion across diverse terrains and scenarios.
\end{itemize}

\section{Related Work}
\label{sec:related}

\subsection{Perceptive Humanoid Locomotion}
\label{sec:rw_perceptive}

Reinforcement-learning-based perceptive locomotion methods have substantially improved the locomotion capabilities of humanoid robots on diverse terrains. Teacher--student distillation guides the student policy to extract the visual features needed for control from egocentric depth images \cite{zhuang2024humanoid,sun2026nyst}; explicit reconstruction methods instead fuse depth observations with proprioceptive history to generate local height maps as policy input \cite{sun2026dpl,sun2026solo,song2025gait}. Other methods construct height maps directly from LiDAR point clouds and odometry, enabling robots to traverse stairs, high platforms, and terrain with sparse footholds \cite{long2025pim,wang2025beambdojo}. However, the accumulation of point clouds over multiple frames relies on odometry poses, whose estimation errors introduce severe drift and geometric distortion. To address these issues, APEX simulates mapping artifacts during training to enhance policy robustness \cite{wang2026apex}, whereas HPC combines privileged state reconstruction with policy distillation to learn noise-robust representations \cite{sun2025perceptive}. In contrast, BriLL learns a terrain latent representation from the mean-subtracted height map and the proprioceptive observation history, and feeds it directly to the policy, reducing the impact of drift-induced vertical offsets on the policy.

\subsection{Local Height Map Construction}
\label{sec:rw_mapping}

In robot-centric elevation mapping, probabilistic fusion methods account for measurement and pose uncertainty, recursively estimating grid-cell heights together with their confidence intervals \cite{fankhauser2018probabilistic}. Graphics processing unit (GPU)-accelerated mapping further speeds up map updates and removes outdated observations through ray-casting-based cleanup \cite{miki2022elevation}. However, multi-frame fusion alone still struggles to recover height information in regions that remain occluded over time. To address this issue, prior work either generates artificially occluded regions via ray casting and uses self-supervised learning to infer the missing height values \cite{stoelzle2022reconstructing}, or reconstructs dense height maps from sparse LiDAR point clouds while estimating per-cell uncertainty \cite{yang2023neural}. For humanoid robots, existing methods maintain past point clouds through confidence decay and combine high-frequency rasterization with an edge-guided network to reconstruct tread geometry \cite{jiang2026omni}. In this work, we exploit tread structures and neighboring valid observations to complete occluded regions without training a separate mapping network, and we update the local height map according to the latest pose.

\begin{figure*}[!t]
\centering
\includegraphics[width=0.85\textwidth]{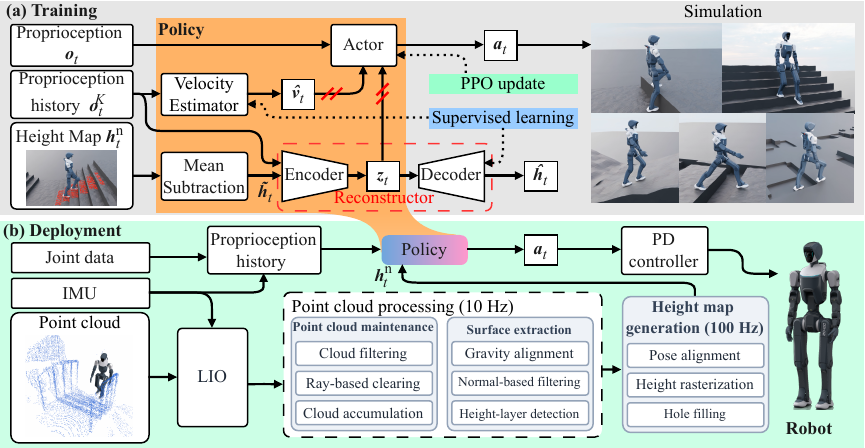}
\caption{Overview of the BriLL framework. (a) Training: the encoder fuses the mean-subtracted height map with the proprioceptive observation history to generate a terrain latent representation. The actor generates actions from this latent representation, the current proprioceptive observation, and the estimated velocity. (b) Deployment: the onboard pipeline processes point clouds at 10~Hz and generates a local height map at 100~Hz according to the latest base pose, providing terrain input to the policy.}
\label{fig:overview}
\end{figure*}

\section{Method}
\label{sec:method}

As shown in Fig.~\ref{fig:overview}, BriLL consists of a whole-body
locomotion policy and an onboard height-map generation pipeline. The policy
combines proprioceptive observations with a terrain representation extracted
from the height map and outputs joint position targets
(Section~\ref{sec:policy}). During real-world deployment, the onboard
pipeline generates a robot-centric local height map online from LiDAR point
clouds and odometry poses for the height-map encoder (Section~\ref{sec:perception}).

\subsection{Height-Map-Based Whole-Body Policy Learning}
\label{sec:policy}

We formulate the humanoid locomotion task as a partially observable Markov
decision process (POMDP) and train the policy and the value network with
proximal policy optimization (PPO)~\cite{schulman2017proximal} under an
asymmetric actor-critic architecture. We train the estimator and the
reconstructor using supervised learning while optimizing the policy with PPO.

\subsubsection{Observation and Action Space}
The policy takes as input the proprioceptive observation $\bm{o}_t$, the
estimated base linear velocity $\hat{\bm{v}}_t$, and the terrain latent
representation $\bm{z}_t$ generated by the reconstructor, and outputs the action
$\bm{a}_t$. The proprioceptive observation $\bm{o}_t \in\R^{72}$ is defined
as
\begin{equation}
\bm{o}_t=\left[\bm{\omega}_t,\ \bm{g}_t,\ \bm{c}_t,\ \bm{q}_t,\ \dot{\bm{q}}_t,\ \bm{a}_{t-1}\right],
\label{eq:obs}
\end{equation}
where $\bm{\omega}_t\in\R^{3}$ is the base angular velocity,
$\bm{g}_t\in\R^{3}$ the projected gravity, $\bm{c}_t\in\R^{3}$ the velocity
commands, $\bm{q}_t\in\R^{21}$ the joint positions,
$\dot{\bm{q}}_t\in\R^{21}$ the joint velocities, and
$\bm{a}_{t-1}\in\R^{21}$ the previous action. Here,
$\bm{c}_t=[v^{\mathrm{cmd}}_{x},\ v^{\mathrm{cmd}}_{y},\ \omega^{\mathrm{cmd}}_{z}]$
consists of the linear-velocity and yaw-rate commands. The action
$\bm{a}_t\in\R^{21}$ is a vector of whole-body joint position targets,
tracked by a proportional--derivative (PD) controller that outputs joint
torques.

During training, the input of the value network consists of the
proprioceptive observation and the privileged observations provided by the
simulator:
\begin{equation}
\bm{s}_t=\big[\bm{o}_t,\ \bm{v}_t,\ \bm{c}_t^{\mathrm{f}},\ \bm{p}_t^{\mathrm{e}},\ \bm{h}_t\big],
\label{eq:priv}
\end{equation}
where $\bm{v}_t\in\R^{3}$ is the ground-truth base linear velocity,
$\bm{c}_t^{\mathrm{f}}\in\R^{2}$ the foot contact states,
$\bm{p}_t^{\mathrm{e}}\in\R^{12}$ the end-effector positions of the hands
and feet, and $\bm{h}_t\in\R^{35\times21}$ the noise-free height map. The
map has a sampling interval of 0.05~m; its longitudinal extent ranges
from 0.5~m behind the robot to 1.2~m in front of it, and its lateral
width is 1.0~m.

\begin{table}[!tb]
\centering
\caption{Reward Terms and Weights}
\label{tab:reward}
\footnotesize
\setlength{\tabcolsep}{2pt}
\begin{tabular}{@{}l>{\raggedright\arraybackslash}p{0.44\columnwidth}r@{}}
\toprule
Reward term & Equation & Weight \\
\midrule
Lin.\ vel.\ tracking & $\exp\big(\!-\|\bm{v}^{\mathrm{cmd}}_{xy}-\bm{v}_{xy}\|^{2}/0.45\big)$ & $1.0$ \\
Ang.\ vel.\ tracking & $\exp\big(\!-(\omega^{\mathrm{cmd}}_{z}-\omega_{z})^{2}/0.4\big)$ & $1.0$ \\
Orientation & $\exp\!\left(-\|\bm{g}_{xy}\|^{2}/0.01\right)$ & $0.45$ \\
Ang.\ vel.\ (xy) & $\exp\!\left(-\|\bm{\omega}_{xy}\|^{2}/0.25\right)$ & $0.2$ \\
Base height & $\exp\big(\!-(h_{\mathrm{b}}-h^{\mathrm{tar}}_{\mathrm{b}})^{2}/0.012\big)$ & $0.25$ \\
Feet air time & $\sum_{f}\max(0,\,0.35-t_{f}^{\mathrm{air}})\,\mathds{1}^{\mathrm{first}}_{\mathrm{c}}$ & $-2.0$ \\
Feet support quality & $\sum_{f}(1-\rho_{\mathrm{sup}})\,\mathds{1}_{\mathrm{c}}$ & $-0.75$ \\
Feet slip & $\sum_{f}\|\bm{v}_{f,xy}\|^{2}\,\mathds{1}_{\mathrm{c}}$ & $-0.05$ \\
Feet impact velocity & $\sum_{f}\max(-v_{f,z},\,0)^{2}\,\mathds{1}_{\mathrm{c}}$ & $-0.6$ \\
Joint position limits & $\sum_{j}\mathds{1}\!\big(q_{j}\notin[q_{j}^{\min},\,q_{j}^{\max}]\big)$ & $-1.0$ \\
Joint velocities & $\sum_{j}(\dot{q}_{j}/\dot{q}_{j}^{\max})^{2}$ & $-0.1$ \\
Joint torques & $\sum_{j}(\tau_{j}/\tau_{j}^{\max})^{2}$ & $-0.055$ \\
Action rate & $\|\bm{a}_t-\bm{a}_{t-1}\|^{2}$ & $-0.006$ \\
Smoothness & $\|\bm{a}_t-2\bm{a}_{t-1}+\bm{a}_{t-2}\|^{2}$ & $-0.001$ \\
Feet stumble & $\sum_{f}\mathds{1}\big[\|\bm{F}_{f,xy}\|>2|F_{f,z}|\big]$ & $-2.5$ \\
Style & $\max\!\left(0,\ 1-\tfrac{1}{4}\big(D(\bm{\phi}_t)-1\big)^{2}\right)$ & $0.5$ \\
\bottomrule
\end{tabular}
\end{table}

\subsubsection{Estimator and Reconstructor}
The architecture of the base linear velocity estimator and the height-map
reconstructor is shown in Fig.~\ref{fig:overview}(a).

Inspired by DreamWaQ~\cite{nahrendra2023dreamwaq}, we estimate the current
base linear velocity with a multilayer perceptron (MLP) velocity estimator $E^{\mathrm{vel}}$ from the last ten
frames of proprioceptive observations
$\bm{o}^{K}_{t}=[\bm{o}_{t},\ \ldots,\ \bm{o}_{t-K}]$ ($K=9$), providing
velocity feedback to the policy:
\begin{equation}
\hat{\bm{v}}_t = E^{\mathrm{vel}}\!\left(\bm{o}^{K}_{t}\right).
\label{eq:vest}
\end{equation}

To cancel the overall vertical offset of the height map, we subtract the
map mean from the noisy height map $\bm{h}_{t}^{\mathrm{n}}$ and obtain
\begin{equation}
\tilde{\bm{h}}_{t}=\operatorname{clip}\!\left(\bm{h}_{t}^{\mathrm{n}}-\tfrac{1}{N}\textstyle\sum_{i=1}^{N}h^{\mathrm{n}}_{t,i},\ -h_{\max},\ h_{\max}\right),
\label{eq:znorm}
\end{equation}
where $N=735$ is the number of height samples and $h_{\max}=1.5\,\mathrm{m}$ is the upper clipping bound. The mean subtraction inevitably removes
the height reference of the original map as well. Under
foot-ground contact constraints, the proprioceptive observation history
provides complementary height cues. We encode $\bm{o}^{K}_{t}$ and
$\tilde{\bm{h}}_t$ separately and fuse their features into the
Height-Reference-Invariant Terrain Representation $\bm{z}_t$, from which
the decoder reconstructs the height map $\hat{\bm{h}}_t$:
\begin{equation}
\bm{z}_t = E^{\mathrm{fus}}\!\left(\left[E^{\mathrm{hist}}\!\left(\bm{o}^{K}_{t}\right),\ E^{\mathrm{map}}\!\left(\tilde{\bm{h}}_t\right)\right]\right),\quad
\hat{\bm{h}}_t = G\!\left(\bm{z}_t\right),
\label{eq:latent}
\end{equation}
where $E^{\mathrm{hist}}$ and $E^{\mathrm{map}}$ are the MLP
observation-history encoder and the convolutional neural network (CNN)
height-map encoder, respectively; $E^{\mathrm{fus}}$ is an MLP fusion
encoder; and $G$ is a CNN decoder.

To recover the robot's height relative to the terrain, we use the
noise-free height map $\bm{h}_t$ (the ground-truth height map generated by the simulator) as the reconstruction target without
subtracting its mean. We supervise velocity estimation with the
ground-truth base linear velocity $\bm{v}_t$. The combined supervised
loss is defined as follows:
\begin{equation}
\mathcal{L}=\mathrm{MSE}(\hat{\bm{v}}_t,\bm{v}_t)+\mathrm{MSE}(\hat{\bm{h}}_t,\bm{h}_t),
\label{eq:sup}
\end{equation}
where $\mathrm{MSE}$ denotes the mean squared error.

\subsubsection{Reward Design}
The reward function comprises task tracking, posture and gait constraints,
motion regularization, and style rewards; the definition and weight of each
term are listed in Table~\ref{tab:reward}. Here, the subscripts $f$ and $j$
denote the feet and the joints, respectively. $h_{\mathrm{b}}$ and $h^{\mathrm{tar}}_{\mathrm{b}}$ denote the base height and its target, respectively. $\bm{v}_f$ is the foot
velocity, and $\bm{F}_f$ is the foot contact force. $t_f^{\mathrm{air}}$ is
the air time of the foot, and $\mathds{1}_{\mathrm{c}}$ and
$\mathds{1}^{\mathrm{first}}_{\mathrm{c}}$ are the indicators of foot contact and of
the first contact after the airborne phase, respectively.
$\rho_{\mathrm{sup}}$ denotes the foot support
ratio~\cite{wang2025beambdojo}. $D$ denotes the adversarial motion prior
(AMP) discriminator~\cite{peng2021amp}. Its input $\bm{\phi}_t$ is a
five-frame history of motion features~\cite{yu2025ssr}.

\subsubsection{Domain Randomization}
To support zero-shot transfer of the policy, we apply domain randomization
to the dynamics parameters and the height-map observations during training,
with the parameter ranges listed in Table~\ref{tab:dr}. In each episode,
random translations and rotations are applied to the height-map sampling
grid to mimic the effect of LiDAR extrinsic calibration errors on the
sampling positions. To simulate height-map latency, we sample terrain
heights using past base positions. For the
height value of each cell, we add Gaussian measurement noise and inject
outliers with a low probability.

\begin{table}[!tb]
\centering
\caption{Domain Randomization Setting}
\label{tab:dr}
\footnotesize
\setlength{\tabcolsep}{2pt}
\begin{tabular}{@{}lllc@{}}
\toprule
 & Parameter & Range / Value & Unit \\
\midrule
\multirow{8}{*}{\emph{Dynamics}} & Friction coefficient & $[0.25,1.25]$ & -- \\
 & Added mass & $[-2.5,7.5]$ & kg \\
 & Center of mass shift & $[-0.05,0.05]$ & m \\
 & Motor strength & $[0.8,1.2]$ & -- \\
 & $K_{p}$/$K_{d}$ factor & $[0.8,1.2]$ & -- \\
 & System delay & $[0,40]$ & ms \\
 & Push force & $[0,100]$ & N \\
 & Push duration & $[0.1,0.3]$ & s \\
\midrule
\multirow{6}{*}{\emph{Height map}} & Mounting position offset & $[-0.01,0.01]$ & m \\
 & Mounting orientation offset & $[-1,1]$ & $^{\circ}$ \\
 & Height map latency & $[30,50]$ & ms \\
 & Measurement noise $\sigma_{\mathrm{n}}$ & $0.02$ & m \\
 & Outlier probability & $0.05$ & -- \\
 & Outlier magnitude & $[0, 1.0]$ & m \\
\bottomrule
\end{tabular}
\end{table}
\subsubsection{Training Details}
We train the policy in Isaac Lab with 4096 parallel environments. Training
for about 20\,000 iterations takes about 20~h on a single RTX 5090 GPU.
Following the terrain curriculum design of prior
work~\cite{rudin2022learning}, we use five terrain classes with varying
difficulty. Difficulty increases with slope inclination, stair riser height,
discrete-obstacle height, gap width, or platform height, with respective
maxima of $25^{\circ}$, $0.25$\,m, $0.2$\,m, $0.8$\,m, and $0.5$\,m. An
episode is terminated early when the base or the torso of the robot makes
contact with the terrain.

\subsection{A Height-Map Generation Pipeline for Structured Terrains}
\label{sec:perception}

We construct the onboard height-map generation pipeline shown in Fig.~\ref{fig:overview}(b), which takes the deskewed point cloud and the base pose provided by FAST-LIO2~\cite{xu2022fastlio2} as input and generates a local height map aligned with the current pose of the robot. The pipeline adopts dual-rate updates: point cloud processing runs at 10~Hz, and the height map is generated at 100~Hz.

\subsubsection{Point Cloud Preprocessing and Accumulation}
At time $t_k$, the pipeline receives the deskewed point cloud $\mathcal{P}_{k}$ in the base frame $\mathrm{b}$ and the pose $\bm{T}^{\mathrm{w}}_{\mathrm{b}}(t_k)$ of the base in the world frame $\mathrm{w}$. We remove the robot's own points in $\mathcal{P}_{k}$ based on the robot's body bounding box and apply radius outlier removal to the near-field regions that are prone to spurious returns.

To mitigate the effects of single-frame point cloud sparsity and self-occlusion, we accumulate past point clouds, improving the local map coverage. Meanwhile, the past point clouds are maintained under a visibility constraint, which alleviates the residual ghost artifacts caused by robot motion and scene changes. Before fusion, the accumulated point cloud of the previous step, $\mathcal{M}_{k-1}$, is transformed into the base frame at the current time using the base poses at $t_{k-1}$ and $t_k$, yielding $\widetilde{\mathcal{M}}_{k-1}$:
\begin{equation}
\widetilde{\mathcal{M}}_{k-1}=\left(\bm{T}^{\mathrm{w}}_{\mathrm{b}}(t_k)\right)^{-1}\bm{T}^{\mathrm{w}}_{\mathrm{b}}(t_{k-1})\,\mathcal{M}_{k-1}.
\label{eq:motioncomp}
\end{equation}
We cast a ray from the LiDAR origin to each measurement point in the current point cloud $\mathcal{P}_{k}$ and remove the accumulated points in $\widetilde{\mathcal{M}}_{k-1}$ that lie between the two endpoints and whose distance to the corresponding ray is smaller than $d_{\mathrm{ray}}$. The cleaned accumulated point cloud is then merged with the preprocessed current point cloud, and local-range cropping and voxel downsampling yield the accumulated point cloud $\mathcal{M}_{k}$.

\subsubsection{Gravity Alignment and Support-Surface Extraction}
\begin{figure}[!t]
\centering
\includegraphics[width=\columnwidth]{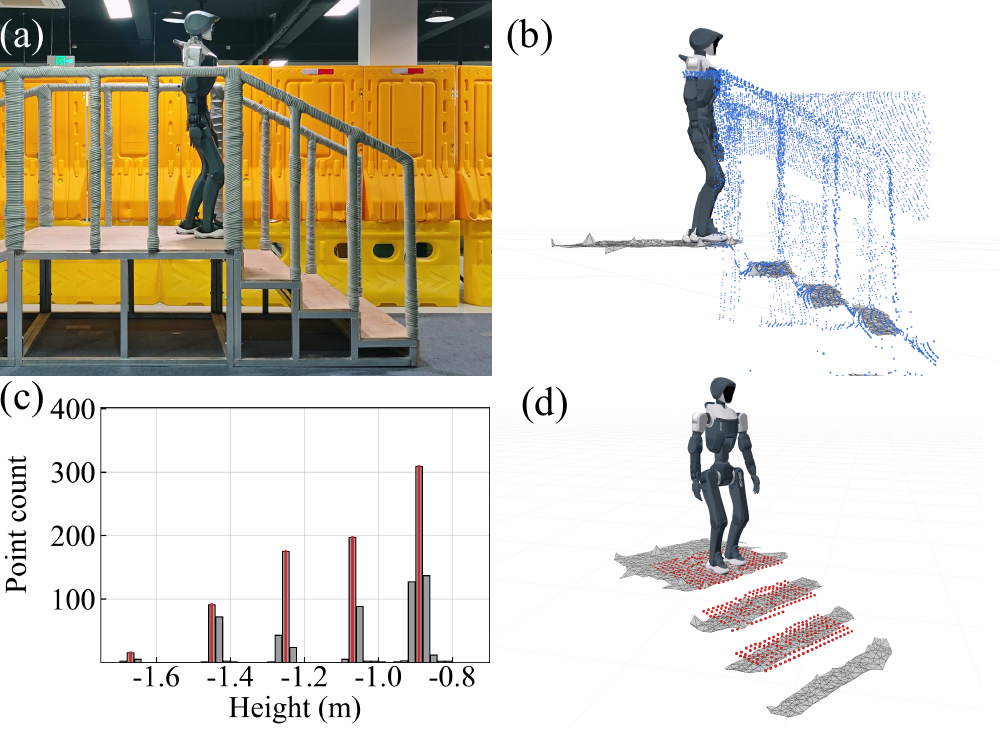}
\caption{Height-map generation on a real staircase. (a) The real-world stair scene; (b) the raw LiDAR point cloud (blue) and the mesh generated from the support point set $\mathcal{F}_{k}$ (gray); (c) the height distribution of the support point set; (d) the completed height map (red).}
\label{fig:heightmapvis}
\end{figure}

To keep the pitch and roll of the base from affecting the representation of terrain height, we rotate the accumulated point cloud $\mathcal{M}_{k}$ into the gravity-aligned frame $\mathrm{g}$. Let $\bm{R}^{\mathrm{w}}_{\mathrm{b}}$ denote the rotation matrix of the base in the world frame at time $t_k$; we extract its yaw angle $\psi$ and construct $\bm{R}^{\mathrm{w}}_{\mathrm{g}}=\bm{R}_{z}(\psi)$. The coordinates of a point $\bm{p}^{\mathrm{b}}$ in the base frame, expressed in the gravity-aligned frame, are given by
\begin{equation}
\bm{p}^{\mathrm{g}}=\left(\bm{R}^{\mathrm{w}}_{\mathrm{g}}\right)^{\top}\bm{R}^{\mathrm{w}}_{\mathrm{b}}\,\bm{p}^{\mathrm{b}}.
\label{eq:gravalign}
\end{equation}
On the gravity-aligned accumulated point cloud, we estimate the local unit normal $\bm{n}$ at each point and retain the points satisfying $|n_z|>\cos 30^{\circ}$, preventing near-vertical structures such as walls from interfering with the ground-height statistics. The filtered set of support points is denoted $\mathcal{F}_{k}$ (Fig.~\ref{fig:heightmapvis}(b)). Each time the point set is updated, we build a height histogram with a bin width of $\delta=0.02$~m (Fig.~\ref{fig:heightmapvis}(c)) and treat the bins whose point count exceeds a threshold as candidate height layers, which are used for the subsequent tread completion.

\subsubsection{High-Frequency Height-Map Generation and Hole Filling}
To balance the computational cost and the real-time performance, the pipeline decouples the low-frequency point cloud processing from the high-frequency height-map generation. Between consecutive point cloud frames, the pipeline transforms the cached support point set $\mathcal{F}_{k}$ at 100~Hz using the latest odometry pose. Equation~\eqref{eq:reproj} maps these points from the gravity-aligned frame at time $t_k$ to the gravity-aligned frame at time $t$:
\begin{equation}
\mathcal{F}_{t}=\left(\bm{T}^{\mathrm{w}}_{\mathrm{g}}(t)\right)^{-1}\bm{T}^{\mathrm{w}}_{\mathrm{g}}(t_k)\,\mathcal{F}_{k},
\label{eq:reproj}
\end{equation}
where $\bm{T}^{\mathrm{w}}_{\mathrm{g}}(t)$ and $\bm{T}^{\mathrm{w}}_{\mathrm{g}}(t_k)$ are the poses of the gravity-aligned frame in the world frame at times $t$ and $t_k$, respectively; the rotation part of the pose is the yaw rotation $\bm{R}^{\mathrm{w}}_{\mathrm{g}}$ in \eqref{eq:gravalign}, and its origin coincides with the base origin.

In the current gravity-aligned frame, we then construct a local grid with its grid origin at $(x_{\min},y_{\min})$ and a cell size of $r$. The cell indices of a point $\bm{p}^{\mathrm{g}}=(x,y,z)\in\mathcal{F}_{t}$ are given by
\begin{equation}
i=\left\lfloor\frac{x-x_{\min}}{r}\right\rfloor,\qquad j=\left\lfloor\frac{y-y_{\min}}{r}\right\rfloor.
\label{eq:gridindex}
\end{equation}
Let $\mathcal{S}_{ij}$ denote the set of the heights of the points in an occupied cell $(i,j)$. A cell at a stair edge may contain the observations from both the upper and lower tread surfaces, in which case averaging underestimates the height of the upper tread; we therefore estimate the cell height using the 80th percentile:
\begin{equation}
h_{ij}=Q_{0.8}\!\left(\mathcal{S}_{ij}\right).
\label{eq:quantile}
\end{equation}

The height samples obtained from the above steps may still contain holes. Due to viewpoint restrictions, some of the lower support surfaces in structured terrains such as stairs, gaps, and high platforms are occluded by the upper-layer edges, and point cloud accumulation alone can hardly recover the missing observations in these regions. To address this problem, we design a completion strategy based on the candidate height layers: empty cells are searched along the robot's forward direction. If the valid observations behind an empty cell correspond to an upper candidate height layer and valid cells exist within a given range ahead of it, the valid cell nearest to the empty cell within the forward search range is selected, and its height is used to fill the empty cell. The remaining empty cells are assigned the median of the valid heights in their neighborhood; if the neighborhood contains no valid cell, a preset value is used. The completed height samples are shown in Fig.~\ref{fig:heightmapvis}(d).

At deployment, the height map $\bm{h}^{\mathrm{n}}_{t}$ generated by this pipeline is mean-subtracted and serves as the input to the height-map encoder in Section~\ref{sec:policy}.

\section{Experiments}
\label{sec:experiments}

To evaluate the effectiveness of the proposed framework, we conduct baseline comparisons and ablation studies in both simulation and real-world environments. This section first introduces the experimental setup and then reports and analyzes the experimental results.

\subsection{Experimental Setup}
\label{subsec:setup}

Our deployment platform is the DR02, a 1.75~m tall, 75~kg full-size humanoid robot from Deep Robotics. With a head-mounted Hesai JT128 LiDAR, the robot captures point clouds at 10~Hz, from which the height-map generation pipeline (Section~\ref{sec:perception}) produces a high-frequency local map. Both the mapping pipeline and policy inference run on the onboard RK3588 processor, with the latter accelerated by ONNX Runtime and running at 50~Hz.

The evaluation in simulation is conducted in Isaac Lab, covering the five terrain classes used for training, all set to the highest difficulty. For each terrain class, 1000 environments are used, and the forward velocity command is fixed at 1.0~m/s. The evaluation metrics are the success rate and the forward velocity tracking root-mean-square error ($\mathrm{RMSE}_x$). The success rate is defined as the fraction of trials that complete a 20~s traversal without early termination. $\mathrm{RMSE}_x$ is the root mean square of the difference between the actual and commanded forward velocities. Both metrics are averaged over tests with ten different random seeds.

Under this evaluation protocol, we compare BriLL with the baselines and the ablation variants. The baselines include:
\begin{itemize}
\item \textbf{PIM}~\cite{long2025pim}: a single-stage height-map locomotion method based on a perceptive internal model.
\item \textbf{SSR}~\cite{yu2025ssr}: a humanoid traversal method based on egocentric depth images.
\item \textbf{Blind}: the policy relies solely on proprioceptive observations without height-map input.
\end{itemize}
In addition, we introduce \textbf{Ideal map} as an ideal-perception reference, which directly takes the noise-free height map as the encoder input. The ablation variants are as follows:
\begin{itemize}
\item \textbf{w/o recon.}: removes the height-map decoder and the reconstruction loss, with the PPO gradients propagating to the height-map encoder through the terrain latent representation $\bm{z}_t$.
\item \textbf{w/o mean sub.}: removes mean subtraction, and the encoder directly takes the noisy height map $\bm{h}_{t}^{\mathrm{n}}$ as input.
\item \textbf{w/o vel.\ est.}: removes the base linear velocity estimator, and the estimated velocity $\hat{\bm{v}}_t$ is excluded from the policy input.
\item \textbf{Recon.\ map input}: replaces the terrain latent representation $\bm{z}_t$ in the policy input with the height map $\hat{\bm{h}}_t$ reconstructed by the decoder.
\end{itemize}
In the real-world experiments, we additionally include \textbf{w/o high-freq.\ update}, which removes the high-frequency update of the height map and feeds the policy with a height map updated at 10~Hz.

\subsection{Simulation Experiments}
\label{subsec:sim}

\begin{table*}[!t]
\centering
\caption{Simulation Results on Five Terrain Classes}
\label{tab:sim}
\footnotesize
\setlength{\tabcolsep}{7pt}
\begin{tabular}{@{}lcccccc@{\hspace{16pt}}cccccc@{}}
\toprule
 & \multicolumn{6}{c}{Success rate (\%)} & \multicolumn{6}{c}{Velocity RMSE$_x$ (m/s)} \\
\cmidrule(lr){2-7}\cmidrule(lr){8-13}
Method & Slope & Stairs & Disc. & Gap & Plat. & Avg. & Slope & Stairs & Disc. & Gap & Plat. & Avg. \\
\midrule
Ideal map & 97.94 & 94.78 & 97.34 & 98.02 & 94.34 & 96.48 & 0.177 & 0.189 & 0.176 & 0.214 & 0.169 & 0.185 \\
\cmidrule(lr){1-13}
\textbf{BriLL} & \textbf{97.54} & \textbf{94.56} & \textbf{95.34} & 94.10 & \textbf{94.20} & \textbf{95.15} & \textbf{0.179} & 0.197 & \textbf{0.189} & \textbf{0.223} & \textbf{0.178} & \textbf{0.193} \\
PIM & 96.42 & 86.78 & 92.80 & 70.14 & 94.18 & 88.06 & 0.199 & 0.204 & 0.193 & 0.325 & 0.185 & 0.221 \\
SSR & 95.06 & 92.68 & 94.40 & \textbf{95.22} & 91.78 & 93.83 & 0.198 & \textbf{0.193} & 0.195 & 0.268 & 0.186 & 0.208 \\
Blind & 94.70 & 87.26 & 94.76 & 53.36 & 86.02 & 83.22 & 0.228 & 0.244 & 0.226 & 0.412 & 0.340 & 0.290 \\
\midrule
w/o recon. & 85.98 & 85.18 & 75.14 & 86.38 & 89.22 & 84.38 & 0.239 & 0.192 & 0.204 & 0.261 & 0.247 & 0.229 \\
w/o mean sub. & 97.70 & 94.63 & 95.12 & 94.46 & 94.05 & 95.19 & 0.182 & 0.194 & 0.194 & 0.219 & 0.182 & 0.194 \\
w/o vel.\ est. & 95.92 & 93.34 & 93.80 & 93.72 & 94.02 & 94.16 & 0.202 & 0.219 & 0.205 & 0.243 & 0.219 & 0.218 \\
Recon.\ map input & 95.34 & 93.84 & 88.66 & 89.64 & 90.88 & 91.67 & 0.194 & 0.204 & 0.196 & 0.233 & 0.191 & 0.204 \\
\bottomrule
\end{tabular}
\end{table*}

Table~\ref{tab:sim} summarizes the simulation results of all methods on the five terrain classes. Compared with the baselines, BriLL achieves the highest average success rate and the lowest average forward velocity tracking error. With the Ideal map as the reference, the average success rate of BriLL under degraded perceptual input is only 1.33 percentage points lower. The blind policy falls behind the perceptive methods on most terrains, with the largest difference on gaps, reflecting the role of exteroception in gap traversal.

\begin{figure}[!t]
\centering
\includegraphics[width=\columnwidth]{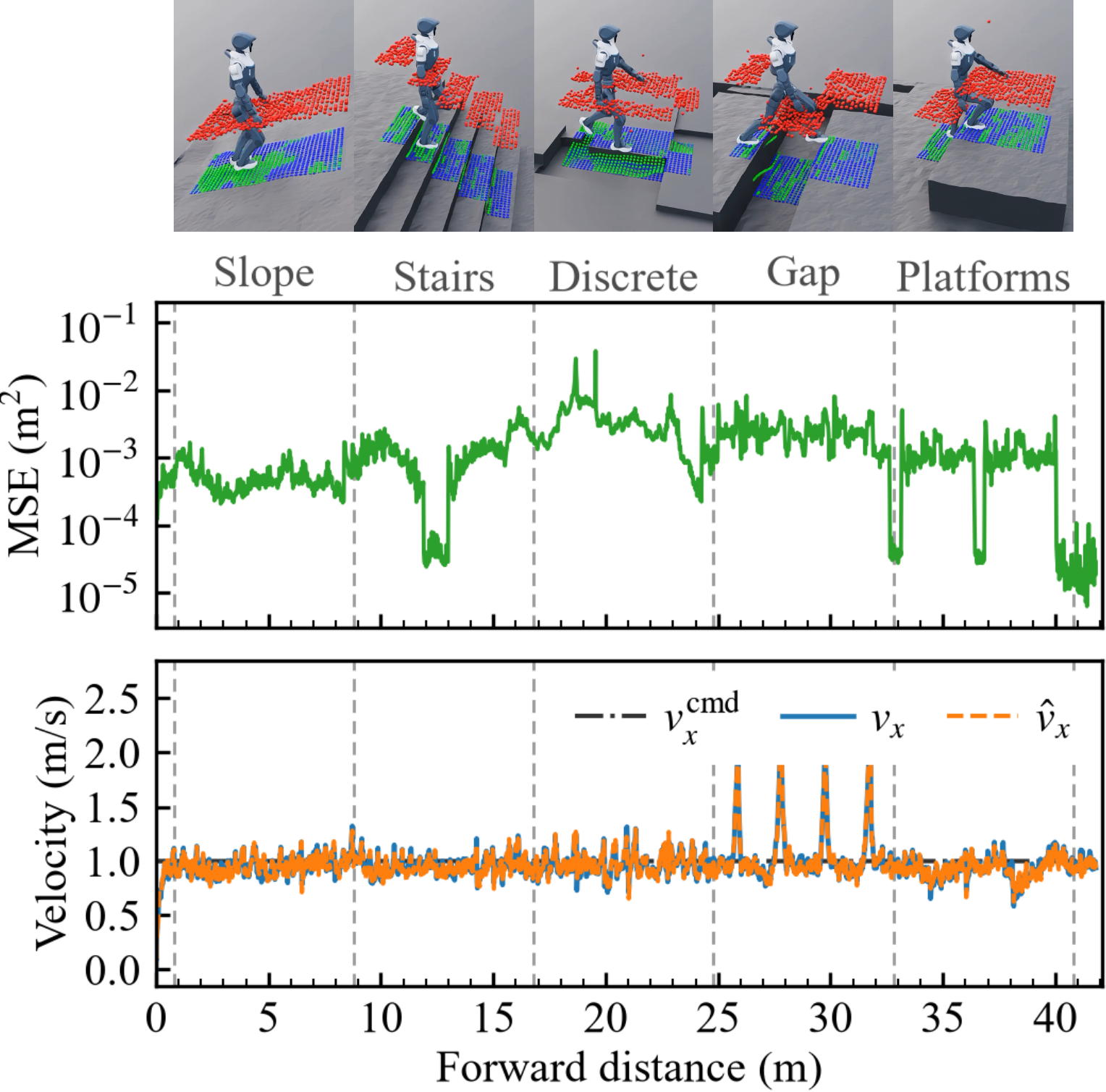}
\caption{Height-map reconstruction and velocity estimation during terrain traversal. The top row shows simulation snapshots, where the red, blue, and green dots denote the mean-subtracted input $\tilde{\bm{h}}_t$, the ground truth $\bm{h}_t$, and the reconstructed height map $\hat{\bm{h}}_t$, respectively; the middle and bottom rows show the reconstruction mean squared error (log scale) and the forward velocity comparison, respectively.}
\label{fig:dynamics}
\end{figure}

Among the ablation variants, \textbf{w/o recon.} exhibits the most pronounced overall performance drop, indicating that noise-free height-map supervision helps learn an effective terrain representation from degraded input. \textbf{w/o mean sub.} performs similarly to the full method, suggesting that mean subtraction causes no noticeable performance loss. \textbf{w/o vel.\ est.} shows increased tracking errors on all terrains, indicating that explicit velocity feedback helps track the commanded velocity. \textbf{Recon.\ map input} achieves lower success rates than the full method, most notably on discrete obstacles and gaps, indicating that adopting the terrain latent representation is more beneficial for traversing such terrains. Given the spike in the reconstruction error of the full method on the discrete-obstacle segment in Fig.~\ref{fig:dynamics}, the degradation of this variant on this terrain may be related to local reconstruction biases entering the policy input directly.

\begin{figure}[!t]
\centering
\includegraphics[width=\columnwidth]{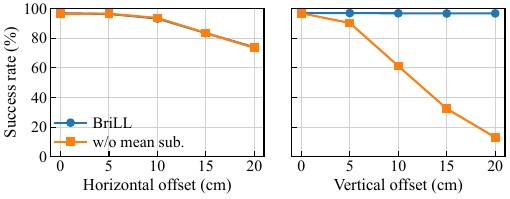}
\caption{Success rates of BriLL and w/o mean sub. under height-map offsets in simulation. (Left) horizontal offsets; (Right) vertical offsets.}
\label{fig:offset}
\end{figure}

To examine the impact of height-map offsets, we apply horizontal and vertical perturbations separately to the input map. As shown in Fig.~\ref{fig:offset}, both methods exhibit similar declines in success rate under horizontal offsets. As the magnitude of the vertical offset increases, the success rate of \textbf{w/o mean sub.} drops substantially, while that of BriLL remains essentially stable. This contrast demonstrates the robustness of the Height-Reference-Invariant Terrain Representation to uniform vertical offsets.

To evaluate terrain reconstruction and velocity estimation, we commanded a constant forward velocity of 1.0~m/s as the robot traversed the five terrain classes in sequence (Fig.~\ref{fig:dynamics}). The top-row snapshots show that the reconstructed height map $\hat{\bm{h}}_t$ matches the ground truth $\bm{h}_t$ well on all five terrain classes. The reconstructed map contains markedly less local noise than the mean-subtracted input $\tilde{\bm{h}}_t$. The reconstruction mean squared error stays on the order of $10^{-3}~\mathrm{m}^{2}$ in general, drops to the order of $10^{-5}~\mathrm{m}^{2}$ on flat regions, and exhibits local spikes on discrete obstacles before falling back. These results indicate that the reconstructor, which fuses the proprioceptive observation history, recovers the relative height between the robot and the terrain from the mean-subtracted noisy height map. The actual forward velocity $v_x$ stays close to the commanded value on most segments, with several short accelerations on the gap segment. The estimated velocity $\hat{v}_x$ closely tracks the ground-truth velocity throughout the traversal, even during the rapid acceleration and deceleration on the gap segment.

\subsection{Real-World Indoor Experiments}
\label{subsec:real}

\begin{figure}[!t]
\centering
\includegraphics[width=0.9\columnwidth]{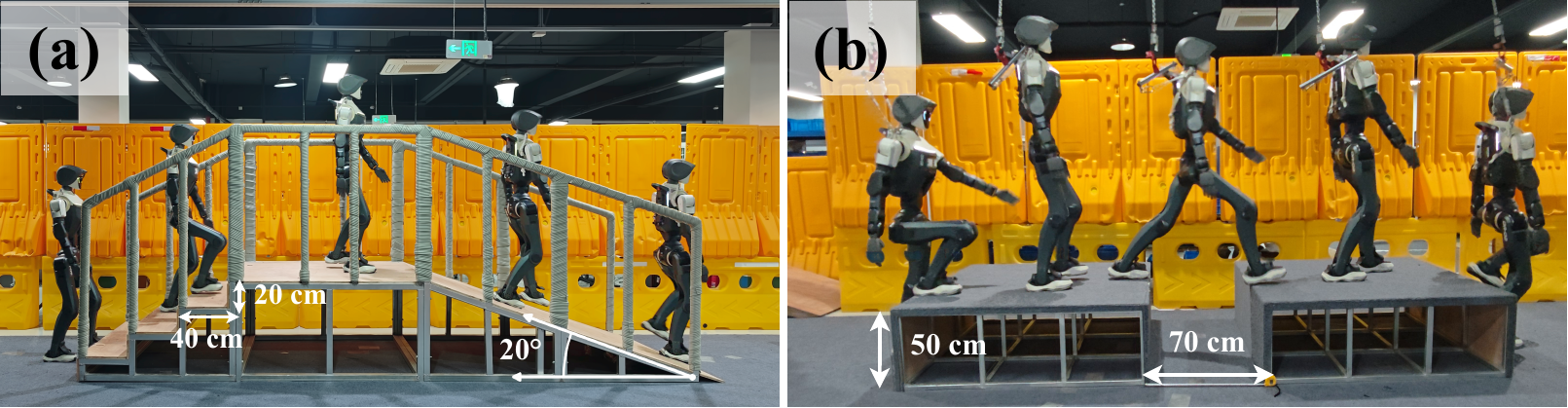}
\caption{Snapshots of the zero-shot real-world deployment of BriLL. The robot traverses stairs with a 0.2~m riser height and a 0.4~m tread depth, negotiates a $20^{\circ}$ slope, crosses a 0.7~m wide gap, and ascends and descends a 0.5~m high platform.}
\label{fig:realscenes}
\end{figure}

We deploy BriLL zero-shot on the DR02 to evaluate its sim-to-real transfer capability. We conduct baseline comparisons and ablation studies on four indoor terrains: stairs, slopes, high platforms, and gaps. Each method is tested 20 times on each terrain, and a trial is considered successful if the robot fully traverses the terrain section without falling. As shown in Table~\ref{tab:real}, BriLL achieves high traversal success rates on all four terrains and outperforms the baselines overall. The robot ascends and descends 0.5~m high platforms and crosses 0.7~m wide gaps. Fig.~\ref{fig:realscenes} further shows the stable foot placement and coordinated whole-body motion of the robot during terrain traversal.

\begin{table}[!tb]
\centering
\caption{Successful Real-World Traversals (out of 20 trials)}
\label{tab:real}
\footnotesize
\setlength{\tabcolsep}{4pt}
\begin{tabular}{@{}lcccc@{}}
\toprule
 & Stairs & Plat. & Gap & Slope \\
Method & (0.2~m) & (0.5~m) & (0.7~m) & ($20^{\circ}$) \\
\midrule
\textbf{BriLL} & \textbf{20} & \textbf{18} & \textbf{19} & \textbf{20} \\
SSR & \textbf{20} & 16 & 17 & \textbf{20} \\
Blind & 11 & 0 & 0 & 18 \\
\midrule
w/o mean sub. & 19 & 13 & 16 & 19 \\
w/o high-freq.\ update & 17 & 16 & 17 & 20 \\
\bottomrule
\end{tabular}
\end{table}

\begin{figure}[!t]
\centering
\includegraphics[width=0.9\columnwidth]{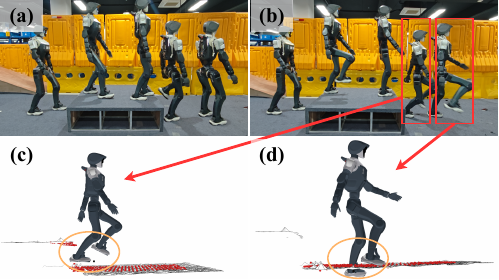}
\caption{Real-world traversal of a 0.5~m high platform: (a) BriLL; (b) w/o mean sub.; (c), (d) onboard height maps for the red-boxed snapshots in (b), respectively. Orange circles highlight the feet and nearby height samples.}
\label{fig:realplat}
\end{figure}

As shown in Fig.~\ref{fig:realplat}, pose estimation errors may cause transient vertical misalignment between the height map and the sole of the support foot during platform traversal. Mean subtraction makes BriLL's terrain representation invariant to uniform vertical offsets in the input height map. For \textbf{w/o mean sub.}, the robot exhibits pronounced torso pitch fluctuations after stepping down and requires repeated gait adjustments to regain stable walking. This variant shows its largest decline in traversal success rate on this terrain.

\begin{figure}[!t]
\centering
\includegraphics[width=0.9\columnwidth]{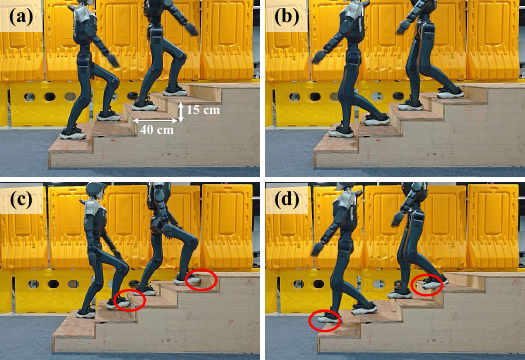}
\caption{Real-world snapshot comparison of BriLL (a, b) and w/o high-freq.\ update (c, d) on indoor stairs with a 0.15~m riser height and a 0.4~m tread depth.}
\label{fig:indoor15_overlay}
\end{figure}

With high-frequency updates disabled (\textbf{w/o high-freq.\ update}), the height map is updated only at 10~Hz. As the robot moves, the map lags behind changes in terrain position relative to the robot. This lag reduces traversal success rates on some terrains by varying amounts. The foot-placement differences between the two methods on the stairs are illustrated in Fig.~\ref{fig:indoor15_overlay}: with this variant, the robot's toe strikes the stair riser during ascent, and its feet land on the tread edges during descent, reducing support stability. In contrast, BriLL maintains precise foot placement throughout the traversal.

\begin{figure}[!t]
\centering
\includegraphics[width=0.9\columnwidth]{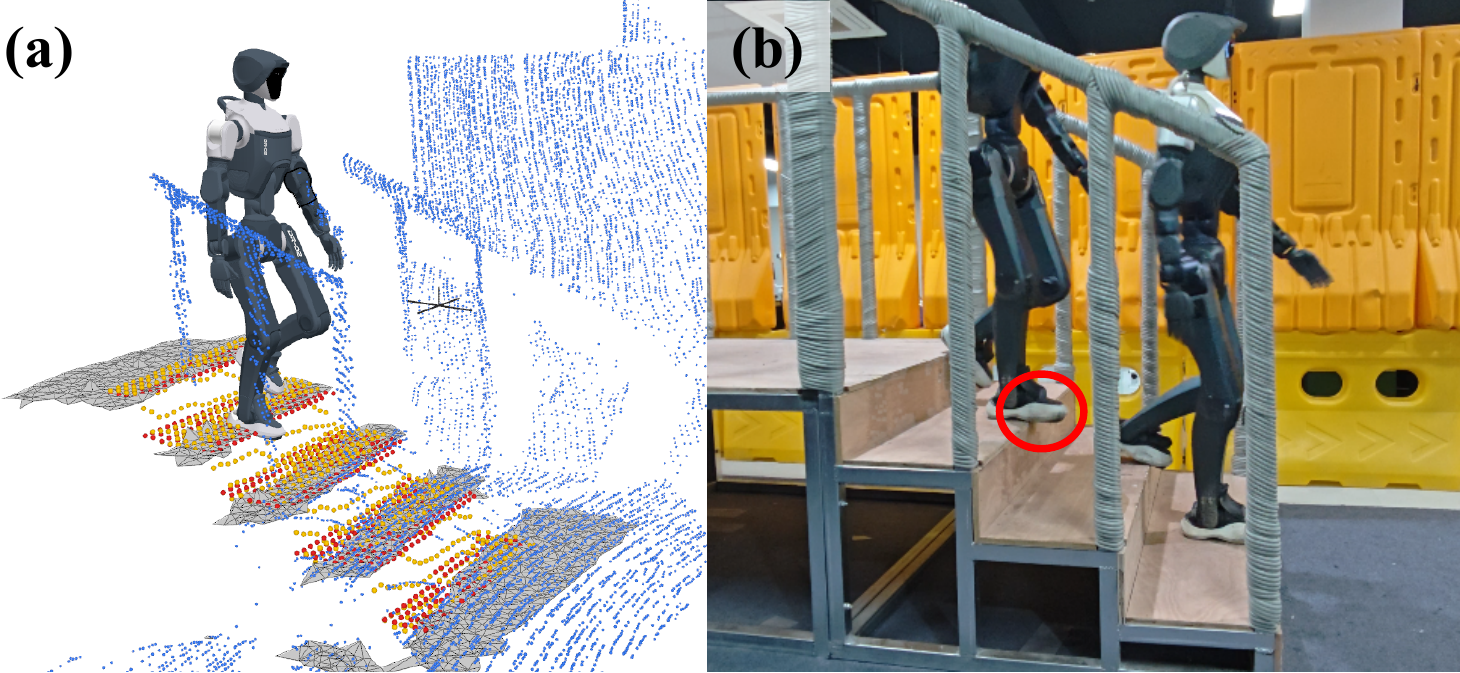}
\caption{Tread-completion ablation on real-world stairs. (a) Height maps with tread completion removed (yellow) and retained (red). (b) Snapshots of descending the stairs with tread completion removed.}
\label{fig:treadabl}
\end{figure}

We further examine the influence of tread completion on foot placement by removing only this step while retaining the remaining hole-filling steps. As shown in Fig.~\ref{fig:treadabl}, with completion removed, the height samples form slanted transitions between adjacent treads in occluded regions. Blurred step edges make it harder to identify the support region. In this setting, the robot places its feet on the step edges.

\begin{figure}[!t]
\centering
\includegraphics[width=0.9\columnwidth]{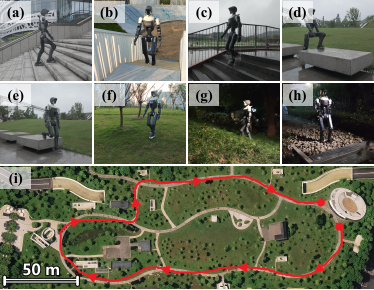}
\caption{Outdoor performance of BriLL. (a)--(c) Walking on outdoor stairs; (d), (e) platform traversal; (f) walking on a grassy slope; (g), (h) nighttime traversal on grass and gravel, respectively; (i) satellite image of the test site, where the red line indicates the walking route.}
\label{fig:outdoor}
\end{figure}

\subsection{Real-World Outdoor Experiments}

\begin{figure}[!t]
\centering
\includegraphics[width=0.9\columnwidth]{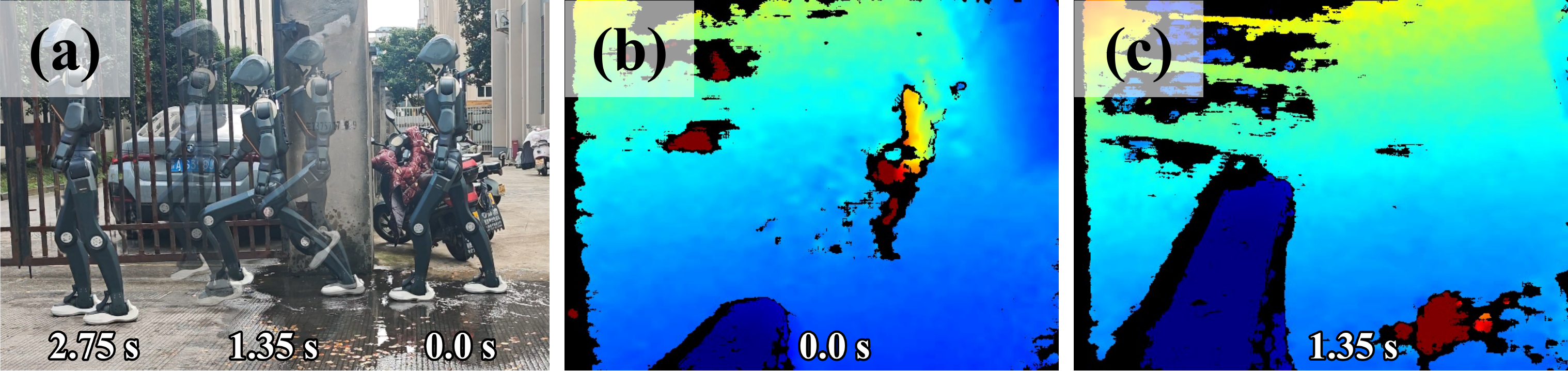}
\caption{Real-world performance of SSR in a water puddle scenario. (a) Snapshots of the robot crossing a water puddle, where the numbers denote the time of each snapshot relative to the rightmost one; (b), (c) the onboard depth images at two instants, where black regions indicate missing depth.}
\label{fig:depthwater}
\end{figure}

As shown in Fig.~\ref{fig:outdoor}, BriLL traverses a range of outdoor terrains, including stairs with varied structures, platforms, and grassy slopes. It maintains stable locomotion when crossing puddles (Fig.~\ref{fig:outdoor}(c), (d), (e)). In contrast, the robot controlled by SSR moves as if crossing a gap, and its onboard depth image contains multiple regions of missing depth (Fig.~\ref{fig:depthwater}). BriLL also traverses grass and gravel stably under low-light conditions at night (Fig.~\ref{fig:outdoor}(g), (h)). Furthermore, the robot completes a continuous 500~m traversal along a park route in 10~min (Fig.~\ref{fig:outdoor}(i)), demonstrating sustained, reliable operation of the height-map pipeline and locomotion policy.

\begin{figure}[!t]
\centering
\includegraphics[width=0.9\columnwidth]{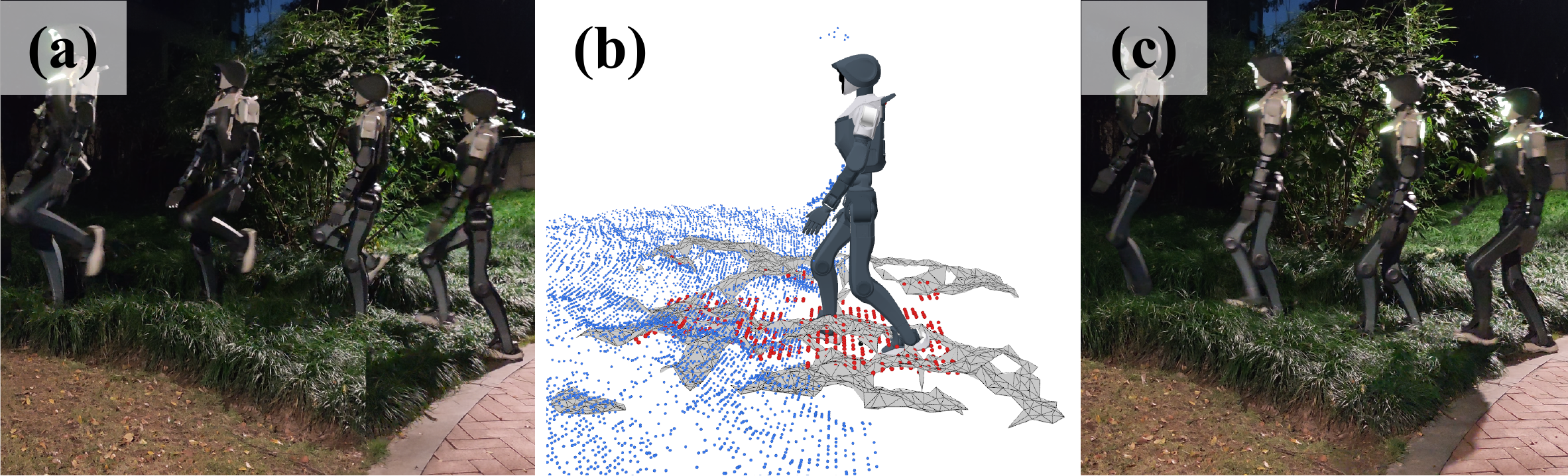}
\caption{Real-world walking comparison in tall grass. (a) and (c) show walking snapshots of w/o mean sub.\ and BriLL, respectively. (b) Onboard perception visualization.}
\label{fig:grass}
\end{figure}

When the robot walks through tall grass, some height samples fall on the vegetation above the actual support surface and create local bumps in the height map (Fig.~\ref{fig:grass}(b)). BriLL cancels the overall vertical offset of the height map through mean subtraction, while proprioception provides cues about the height of the robot relative to the support surface. Under such observation bias, \textbf{w/o mean sub.} lifts its legs excessively, whereas BriLL maintains a stable gait (Fig.~\ref{fig:grass}(a), (c)), showing greater robustness to this type of perception degradation.

\section{Conclusion}
\label{sec:conclusion}

In this work, we proposed BriLL, a framework for perceptive humanoid locomotion based on LiDAR height maps. The framework fuses mean-subtracted height maps with proprioception to learn the Height-Reference-Invariant Terrain Representation, and combines temporal point cloud maintenance, tread-structure-guided completion, and high-frequency pose alignment to improve how accurately the onboard height maps represent the terrain. Experimental results demonstrate that the framework helps bridge the perception gap between simulated and real-world height maps, supporting stable traversal of complex terrains by humanoid robots.

However, the current framework still has limitations. Mean subtraction cancels the overall vertical offset of the input height map but cannot completely eliminate the influence of pose estimation errors. Constrained by scene priors, tread completion is limited to structured terrains, while the 2.5-D height map can hardly represent multilevel spatial structures. In the future, we will explore extracting 3-D geometric features directly from LiDAR point clouds to build richer scene representations.

\balance \bibliographystyle{IEEEtran}
\bibliography{refs}

\end{document}